\documentclass{article}

\usepackage[final,dblblindworkshop]{neurips_2026}
\workshoptitle{Foundation Models for Temporal Systems}

\usepackage[utf8]{inputenc}
\usepackage[T1]{fontenc}\usepackage{xcolor}

\usepackage{hyperref}
\usepackage{url}
\usepackage{booktabs}
\usepackage{array}
\usepackage{amsmath,amssymb}
\usepackage{microtype}
\usepackage{tabularx}
\usepackage{graphicx}
\usepackage{enumitem}

\newcommand{\dord}{D_{\mathrm{order}}}

\title{Diagnosing Information Dependence in Time-Series--Text Alignment}

\author{%
  Ranyi Luo\\
  Eindhoven University of Technology\\
  \texttt{r.luo@student.tue.nl}
  \And
  Yuanyuan Deng\\
  Eindhoven University of Technology\\
  \texttt{y.deng2@tue.nl}
  \And
  Songgaojun Deng\\
  Eindhoven University of Technology\\
 \texttt{s.deng@tue.nl}
}
\begin{document}
\maketitle

\begin{abstract}
Time-series--language models align numerical time series with natural language, enabling tasks such as retrieving a series from a description or answering questions about its patterns.
They are typically evaluated by aggregate retrieval or question-answering scores, showing whether a model succeeds but not what information supports that success.
For example, in a reproduced evaluation of CLaSP, a contrastive model for retrieving time series from text, a randomly initialized model scores as high as the trained one.
We introduce three diagnostics to test what input information a model's performance relies on: swapping one semantic component of a description, perturbing temporal order, and progressively reducing sequence information.
We apply the diagnostics to three models (CLaSP, TRACE, and ChatTS) across three datasets (SUSHI, TRUCE, and NOAA). 
Results show that models that reliably reject random distractors can fail when the distractor differs in only one semantic component. Shuffling the series hurts all three models, yet this alone does not show reliance on temporal order. When each series' values are randomly redrawn from that series, CLaSP still retrieves some correct matches on SUSHI, more than with Gaussian noise of the same mean and variance. On TRUCE, the remaining performance could be explained by series length alone. Together, the diagnostics form an information-dependence profile, which describes what information supports a model's performance.
Code is available at: 
\url{https://github.com/RaneeLuo/time-series-text-diagnostics.git}.

\end{abstract}

\section{Introduction}
\label{sec:intro}
Time-series--language models retrieve a series from its description~\citep{ito2025clasp,chen2026trace} or answer questions about its patterns~\citep{xie2024chatts}. Such a model may retrieve the series described as ``decreases at the end'' without distinguishing a decrease from an increase, without being sensitive to when the change occurs, or by exploiting cues such as series length. Aggregate retrieval and question-answering scores cannot separate these possibilities. Semantic distinctions, temporal order, and order-free cues such as length may all support the same score.

In our reproduction of the contrastive retriever CLaSP~\citep{ito2025clasp}, relevance is evaluated by an auxiliary text-similarity judge. Under one configuration, this judge accepts $99.7\%$ of query--candidate pairs, so a trained retriever and a randomly initialized one obtain mean average precision at 10 (mAP@10) of $0.997$ and $0.999$ (App.~\ref{app:saturation}). An aggregate score alone does not reveal what information supports the measured alignment. We therefore ask:
\textbf{\emph{What information actually supports a model's
time-series--text alignment?}}

Prior work shows that strong benchmark performance can coexist with unintended cues or weak sensitivity to relevant information~\citep{geirhos2020shortcut,yuksekgonul2022and,tan2024language}. Time-series benchmarks have also expanded evaluation beyond aggregate scores to feature understanding and robustness tests~\citep{fons2024evaluating,yin2026mmts,sen2025bedtime}, but they do not isolate which input information supports alignment between a series and its description. These motivate us to test how performance changes when one type of input information is altered.
We interpret each change against a control, such as a random distractor for semantic swaps, or descriptions whose meaning does not depend on order for shuffling.

We introduce three complementary diagnostics: swapping one semantic component of a description, perturbing temporal order, and progressively reducing sequence information. Together, they characterize sensitivity to fine-grained semantic distinctions, responses to temporal-order perturbations, and what reduced information remains sufficient for measurable performance. We apply the diagnostics to CLaSP~\citep{ito2025clasp}, TRACE~\citep{chen2026trace}, and ChatTS~\citep{xie2024chatts}, producing an information-dependence profile for each model--dataset pair.

\section{Diagnostic Framework}
\label{sec:method}

\begin{figure*}[t]
\centering
\includegraphics[width=0.98\textwidth]{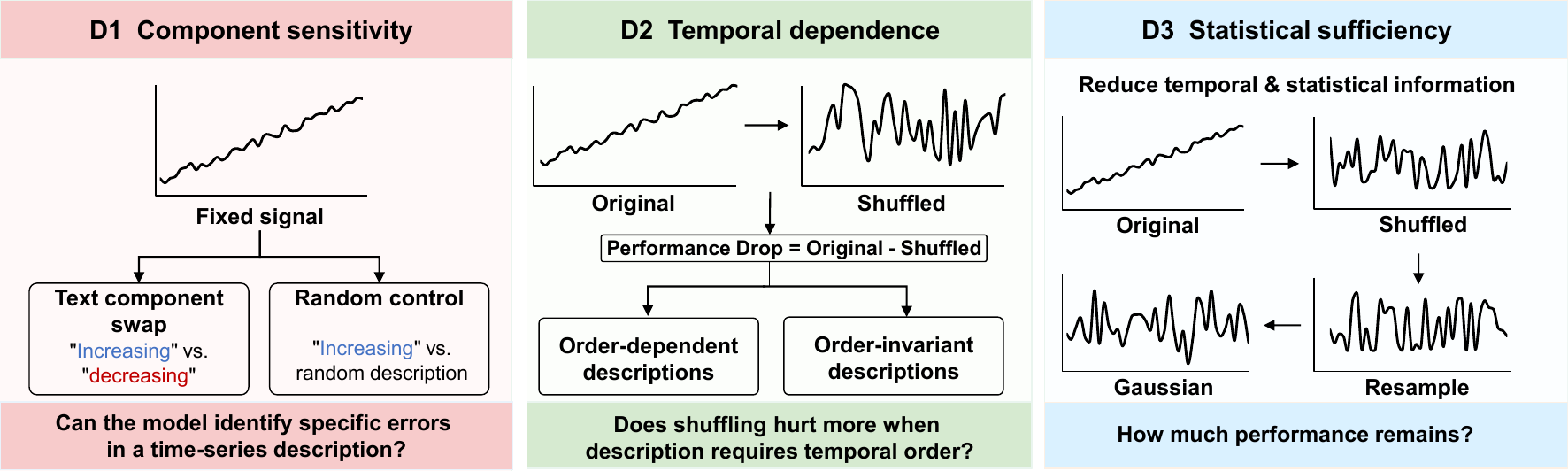}
\caption{\textbf{Diagnostic framework.}
D1 replaces one semantic component of a description and uses a matched random distractor as a control.
D2 perturbs temporal order and, where available, contrasts order-dependent with order-invariant descriptions.
D3 progressively reduces the information in the input to find the most reduced input that still supports above-chance performance.
}
\label{fig:framework}
\end{figure*}

Figure~\ref{fig:framework} gives an overview of the three diagnostics. Each changes the series or its description and compares performance against a reference condition.

We use accuracy for all D1 comparisons and for ChatTS in D2--D3, and mean reciprocal rank (MRR) for CLaSP and TRACE in D2--D3. Within each comparison, 
$\Delta=S_{\mathrm{ref}}-S_{\mathrm{pert}}$ defines the drop from a reference to a perturbed condition on the same metric. 
Comparisons with a near-chance reference score are marked \textsc{void}, since a drop from near chance cannot show what information the model uses.

\textbf{D1: component sensitivity.} Each test pairs a series with its correct description and one alternative (App.\ Fig.~\ref{fig:d1-example}). In the swap condition, the alternative changes the text describing one semantic component, such as the trend direction. In the random-distractor control, the alternative is the description of a series from a different class. A large $\Delta=S_{\mathrm{random}}-S_{\mathrm{swap}}$ means that the model rejects random distractors more easily than it distinguishes between similar descriptions.
We also record decision margins, the score difference between the two options.

\textbf{D2: temporal-order dependence.} We perturb temporal order, for example by shuffling the series, while keeping the descriptions fixed (App.\ Fig.~\ref{fig:d2-example} illustrates three perturbations). Because shuffling also changes continuity and other local structure, the
resulting loss does not necessarily depend on temporal order.
Where possible, we split descriptions into order-dependent (e.g., ``decreases at the end'') and order-invariant ones, and report the order-specific effect $\dord=\Delta^{\mathrm{dep}}-\Delta^{\mathrm{inv}}$. Otherwise, we report the performance drop under shuffling without attributing it to temporal order.

\textbf{D3: statistical sufficiency.} We progressively reduce sequence information:
original $\rightarrow$ shuffled $\rightarrow$ resampled $\rightarrow$ matched Gaussian (App.\ Fig.~\ref{fig:chatts-d3-example}). Resampling draws values with replacement from the original series, keeping its length. Gaussian surrogates are drawn from a normal distribution with the original mean and variance. 
All surrogates pass through each model's usual preprocessing. 
A residual is interpreted only if it is above chance and distinguishable from the next, more reduced condition. D3 therefore shows which reduced inputs are \emph{sufficient} for measurable performance, not what the model uses on the full input.

\section{Experimental Setup}\label{sec:setup}

We use three datasets: SUSHI-Tiny~\citep{kawaguchi2024sushi} (SUSHI), a synthetic univariate time series dataset; TRUCE~\citep{jhamtani2021truth}, which pairs short univariate series with human-written captions; and the NOAA weather data with text descriptions, as used by TRACE~\citep{chen2026trace}.

We evaluate three models: two time-series--text retrievers, CLaSP~\citep{ito2025clasp} and TRACE~\citep{chen2026trace}, and the multimodal language model ChatTS~\citep{xie2024chatts}. For \textbf{CLaSP}, we use our reimplementation, which replaces the original Informer signal encoder with a standard Transformer and otherwise follows the published architecture and training settings.
We train the model with three different random seeds and evaluate each on 878 captions and 386 candidate series (MRR $.141\pm.008$, chance $.017$; App.~\ref{app:setup}, Table~\ref{tab:clasp-base}). For \textbf{TRACE}, we use the authors' released checkpoint on 2{,}006 NOAA test pairs. Because TRACE randomly masks part of the input at inference, we repeat each run with three mask seeds (MRR $.556\pm.007$ on 2{,}005 order-dependent queries, chance $.0041$; App.~\ref{app:setup}). For \textbf{ChatTS}, we use the released 14B checkpoint from the original paper. For each question, it selects the answer option with the higher likelihood, and every question is asked with both answer orders (App.~\ref{app:setup}). 
For D1, CLaSP, ChatTS, and a negative control are evaluated on the same 5{,}540 questions built from 279 SUSHI series (App.~\ref{app:d1}). The negative control applies a general text-embedding model to the series serialized as integers.

A human annotator checked every eligible swap for SUSHI fluctuation type (C4) and NOAA temperature-trend direction (N3).
For the SUSHI trend-family swaps (C2) evaluated with ChatTS, human review did not cover every item, so ambiguity in some descriptions could have contributed to the observed accuracy gap.

Confidence intervals resample the independent unit, so when several D1 questions share a series, we resample series rather than questions. Retrieval comparisons are paired by query. For TRACE, each perturbed run is compared with an unperturbed run using the same mask seed. Because metrics and candidate pools differ across models, results are compared only within each model (App.~\ref{app:setup}).

\begin{table}[t]
\centering
\footnotesize
\caption{\textbf{Information-dependence profiles.} Main finding of each evaluated diagnostic for each model--dataset pair. ``---'' denotes no result reported.}
\label{tab:profiles}
\setlength{\tabcolsep}{4pt}
\renewcommand{\arraystretch}{1.08}
\begin{tabularx}{\linewidth}{@{}l>{\raggedright\arraybackslash}X>{\raggedright\arraybackslash}X>{\raggedright\arraybackslash}X@{}}
\toprule
Model / dataset & D1: Component sensitivity & D2: Temporal-order dependence & D3: Statistical sufficiency \\
\midrule
CLaSP / SUSHI & Weakest on fluctuation type & Large shuffle loss$^{*}$ & Value-distribution residual \\
CLaSP / TRUCE & --- & Order-specific evidence in 2/3 seeds$^{\dagger}$ & Length-consistent residual \\
TRACE / NOAA & Weakest on trend direction & Large shuffle loss$^{\ddagger}$ & Small residual \\
ChatTS / SUSHI & Weakest on trend family (e.g., linear vs.\ exponential growth)$^{\S}$ & Large shuffle loss & None detected \\
ChatTS / TRUCE & --- & Moderate shuffle loss & None detected \\
\bottomrule
\end{tabularx}

\vspace{1mm}
\begin{minipage}{\linewidth}
\footnotesize
\emph{Large} and \emph{moderate} describe losses within each model and are not comparable across models.
\emph{None detected} means that no above-chance residual was detected at the resampling stage.
$^{*}$SUSHI has only four order-invariant captions.
$^{\dagger}$TRUCE uses 18 order-invariant captions, with groups not matched on all non-order properties.
$^{\ddagger}$NOAA has no order-invariant descriptions.
$^{\S}$The ChatTS trend-family swaps were not all checked by hand.
\end{minipage}
\end{table}

\section{Results and Discussion}
\label{sec:results}

Table~\ref{tab:profiles} summarizes the findings for each model and dataset, and full results are in App.~\ref{app:quantitative-summary}.

\paragraph{Random distractors can conceal difficulty with fine-grained semantic distinctions (D1).}
CLaSP and ChatTS are tested on the same SUSHI questions but differ in which swaps affect them most.
CLaSP is most affected by fluctuation type, with $60.3\%$ accuracy (95\% CI $[56.7,64.1]$) on human-checked fluctuation-type swaps.
ChatTS is most affected by trend family. Its random-distractor--swap gap is $32.6$ percentage points $[27.5,38.0]$ for trend-family swaps, compared with $7.5$ $[3.4,11.6]$ for human-checked fluctuation-type swaps.
TRACE likewise separates random distractors more reliably than alternatives that differ in trend direction.
Evaluation with random distractors therefore overstates how well these models distinguish similar descriptions.

\paragraph{Shuffle loss alone does not establish temporal-order dependence (D2).}
Full shuffling degrades all three models, but it disrupts continuity and other local structure as well as temporal order.
For TRACE on NOAA, MRR falls by about $98\%$, but NOAA has no order-invariant descriptions, so this loss cannot be attributed to temporal order specifically.
For CLaSP on TRUCE, comparing order-dependent with order-invariant captions gives more direct evidence of order dependence. $\dord$ is positive in all three seeds, with confidence intervals excluding zero in two. The two caption groups may also differ in pattern type or difficulty, which limits this evidence.

\begin{figure}[]
\centering
\includegraphics[width=0.9\linewidth]{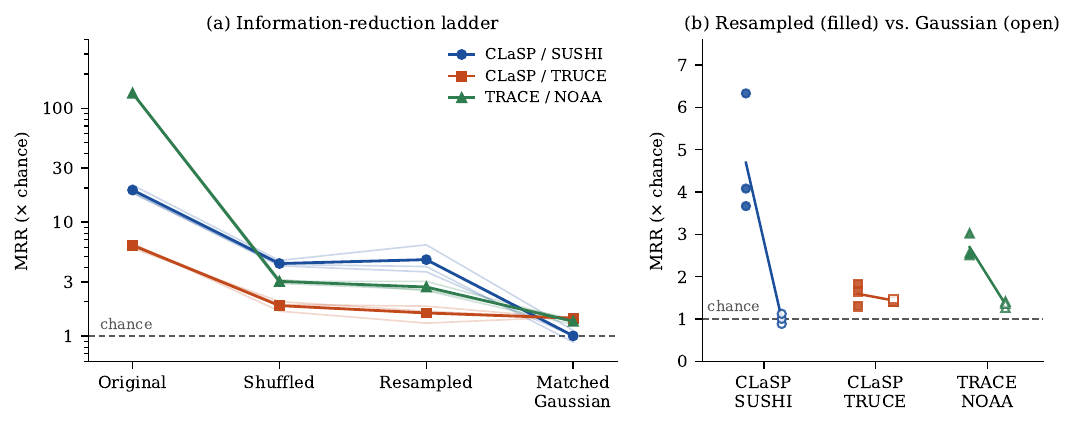}
\caption{\textbf{Information reduction in the retrieval models.}
(a) Performance across the four input conditions; the vertical axis is logarithmic.
(b) Resampled inputs (filled markers) versus matched Gaussian inputs (open markers).
Both panels report MRR relative to each task's chance level, indicated by the dashed line.
Residual performance is interpreted when it remains above chance and is distinguishable from the next, more reduced condition; detailed statistical results are in appendix.}
\label{fig:ladder}
\end{figure}

\paragraph{Most performance is lost once order is removed (D3).}
Figure~\ref{fig:ladder} shows outcomes as sequence information is progressively reduced.
For CLaSP on SUSHI, resampling exceeds matched Gaussian replacement by $0.052$--$0.094$ MRR, with confidence intervals excluding zero in all three seeds, so properties of the value distribution beyond mean and variance support some retrieval.
For CLaSP on TRUCE, resampling gives no detectable advantage over matched Gaussian replacement, and the remaining performance is consistent with a length cue, since series length varies across candidates and is preserved by both reductions. TRACE on NOAA retains a statistically supported residual at the resampling stage, but only $1.8\%$--$2.2\%$ of its original MRR.
This residual may include cross-channel structure, because resampling preserves the joint values at each time step whereas Gaussian replacement draws channels independently.
For ChatTS on both SUSHI and TRUCE, no above-chance residual is detected at the resampling stage.

\section{Conclusion}
\label{sec:conclusion}
Time-series--language models are typically evaluated by aggregate retrieval or question-answering scores, which show whether a model succeeds but not what information supports that success. Our diagnostics show that information dependence varies across models and datasets, and they reveal when a metric or dataset cannot support the intended test. Time-series--text alignment is therefore better evaluated as a property of a model--dataset pair than as a single aggregate score. We recommend reporting these diagnostics alongside aggregate scores, stating how large each effect is, whether it is statistically supported, and what the available controls allow one to conclude.

\bibliographystyle{plainnat}
\bibliography{references}

\newpage
\appendix

\section{Extended Setup}
\label{app:setup}

\paragraph{Models.}
CLaSP is evaluated as a reimplementation validated against the published specification; three independent checkpoints (seeds 42/43/44) are trained, every diagnostic is run on all three, and cross-seed agreement is the replication criterion. TRACE is evaluated from the authors' released checkpoint (hard-negative mining, 32 negatives) through a repaired reproduction pipeline; the released protocol applies a random $30\%$ input mask at inference, so all runs repeat with mask seeds 13/14/15, each against its own frozen unperturbed result. ChatTS uses the pinned paper-era ChatTS-14B revision and deterministic next-token scoring over two answer letters; both answer orders are evaluated for every item. ChatTS uses 16-point patches, a 2,048-point limit, and an offset/scaling prefix. TRACE resampling draws multichannel time-step vectors jointly, whereas Gaussian replacement draws channels independently; the contrast can therefore reflect cross-channel dependence as well as marginal distribution shape. The negative control is \texttt{text-embedding-3-large} over a fixed integer serialization of the values, providing an empirical negative-control reference rather than an assumed exact-chance floor; near-chance cells are treated as \textsc{void} for substantive shortcut interpretation and retained as instrument checks.

\paragraph{Data.}
SUSHI-Tiny~\citep{kawaguchi2024sushi} contains 1{,}400 length-2{,}048 synthetic univariate signals whose 140 classes are the full product of seven fluctuation types and twenty shapes. TRUCE~\citep{jhamtani2021truth} contains length-12 univariate series with crowd-authored captions. The NOAA test split contains 2{,}006 rows, seven weather channels, at most 186 steps, with description-to-series retrieval as the primary direction.

\paragraph{Baselines.}
CLaSP's frozen baseline by query source is given in Table~\ref{tab:clasp-base}. With 386 candidates, chance is approximately $0.003$ (R@1), $0.026$ (R@10), $0.017$ (MRR). SUSHI Recall@1 varies substantially across checkpoints (relative seed SD $0.32$), so MRR and Recall@10 are the primary metrics and no conclusion rests on Recall@1.

\begin{table}[h]
\centering\small
\caption{CLaSP frozen retrieval baseline by query source, mean $\pm$ SD over three checkpoints.}
\label{tab:clasp-base}
\begin{tabular}{@{}lccccc@{}}
\toprule
Query source & $n$ & Recall@1 & Recall@5 & Recall@10 & MRR \\
\midrule
All   & 878 & $.049 \pm .006$ & $.221 \pm .010$ & $.331 \pm .012$ & $.141 \pm .008$ \\
TRUCE & 738 & $.033 \pm .004$ & $.154 \pm .013$ & $.243 \pm .014$ & $.105 \pm .004$ \\
SUSHI & 140 & $.136 \pm .043$ & $.571 \pm .007$ & $.790 \pm .008$ & $.328 \pm .035$ \\
\bottomrule
\end{tabular}
\end{table}

\paragraph{TRACE baseline.}
The frozen description-to-series baseline is computed on 2{,}005 order-dependent queries within the 2{,}006-candidate NOAA pool. Across inference-mask seeds 13/14/15, MRR is $.556\pm.007$ (mean $\pm$ SD), compared with chance MRR $.0041$. Each perturbed run is compared with the frozen baseline for the same mask seed.

\paragraph{Suggested diagnostic protocol.}
(1) Establish viability: measure the unperturbed score against the pool's chance level; if the ratio is not clearly above 1, stop and mark \textsc{void}. (2) D1, one pass: single-component swaps plus matched-random distractors on the same items; report gap \emph{and} margin; human-certify any headline component and report the certification chain including attrition. (3) D2, two to four passes: full shuffle plus at least one milder perturbation; classify descriptions by order-dependence and report $\dord$ with both group references; if no invariant group exists, report that as a V3 finding and restrict the claim to a perturbation profile. (4) D3, three passes: shuffled $\rightarrow$ resampled $\rightarrow$ matched Gaussian over the whole pool, processed through the pinned model-specific input pipeline; read the last two rungs against a length matcher. (5) Controls: an untrained version of the same architecture plus an empirical negative control through every arm, with \textsc{void} conditions pre-declared. This is a suggested diagnostic protocol, not a measured cost estimate; evaluation cost depends on the number of constructed alternatives, seeds, controls, and answer orders.

\paragraph{Reproducibility.}
All code, perturbation and surrogate definitions, per-item human judgements, per-seed results, and the experiment record are available at \url{https://github.com/RaneeLuo/time-series-text-diagnostics}. The $\pm.05$ equivalence margin was motivated by baseline seed variability but fixed after inspecting D1 point estimates, before its later applications. TRACE is evaluated from the authors' released checkpoint; we release the repaired pipeline but not the checkpoint.

\paragraph{Computational resources.}
The recorded initial CLaSP baseline training run used an NVIDIA T4 GPU on Google Colab, completing 21 epochs at approximately 39 seconds per epoch (about 14 minutes). This timing covers one training run, rather than all three checkpoints or the subsequent diagnostics. A recorded TRACE baseline reproduction took approximately 65 minutes on CPU, primarily for initial text-embedding computation; rerunning that evaluation with cached embeddings took approximately four minutes.

ChatTS used FP16 inference on a rented NVIDIA A100 GPU without fine-tuning. D1--D3 produced 11{,}080, 9{,}340, and 10{,}936 scored answer presentations, respectively, including both answer orders. The recorded inference times were approximately 11.1, 7.1, and 8.2 minutes, totaling 26.4 minutes (0.44 hours). These timings exclude session preparation and separate validation checks. The available records do not establish peak memory usage or the total cost of all training, diagnostic, preliminary, and unsuccessful runs.

\paragraph{Third-party assets and licensing.}
SUSHI-Tiny is distributed under CC BY 4.0, and the official TRUCE code-and-data repository declares Apache 2.0. Our CLaSP implementation follows the published specification and uses the Apache-2.0-licensed T5-Small checkpoint. The Nomic text encoder used with TRACE, and the MiniLM and DistilBERT auxiliary scorers, also declare Apache 2.0. The official ChatTS code repository uses the MIT License, whereas the LICENSE file accompanying our pinned paper-era ChatTS-14B checkpoint specifies Apache 2.0. The \texttt{text-embedding-3-large} control is accessed through the OpenAI API and is subject to the applicable service terms.

These statements distinguish repository-level licenses, model licenses, and service terms; they do not assign a single license to all study materials. Explicit terms covering the TRACE code, released checkpoint, and processed NOAA time-series--text data could not be located in the inspected release sources. The licensing status of the processed release, including its text, is therefore left unresolved rather than inferred from that of the underlying weather observations.

\section{Related Work}
\label{app:related-work}

\paragraph{Time-series--text alignment.}
Recent models connect numerical time series with natural language through retrieval and question answering. CLaSP~\citep{ito2025clasp} learns contrastive representations for retrieving signals from descriptions of their characteristics. TRACE~\citep{chen2026trace} incorporates textual context into time-series representations through fine-grained channel-level alignment and hard-negative mining. ChatTS~\citep{xie2024chatts} integrates time-series inputs into a multimodal language model trained on synthetic descriptions and question--answer pairs. These approaches provide different interfaces for studying alignment. Our evaluation examines information dependence within each interface; it does not treat retrieval ranks and forced-choice accuracy as a common capability scale.

\paragraph{Benchmarks for time-series understanding.}
Existing evaluations already extend beyond aggregate task scores. \citet{fons2024evaluating} organize time-series features into a taxonomy and evaluate feature understanding, including sensitivity to input formatting and sequence length. MMTS-BENCH~\citep{yin2026mmts} covers structural awareness, feature analysis, temporal reasoning, sequence matching, and cross-modal alignment. BEDTime~\citep{sen2025bedtime} evaluates description recognition, differentiation, and generation, and includes robustness tests under input perturbations. Its recognition and differentiation tasks construct incorrect options using dissimilarity-based sampling. Our D1 comparison instead contrasts single-component substitutions with matched-random distractors on the same signals. More broadly, we complement benchmark coverage and robustness assessment by connecting each performance contrast to a specific interpretive question and the controls available to answer it.

\paragraph{Compositional sensitivity and unintended cues.}
Research on shortcut learning shows that benchmark success can be supported by decision rules that fail under more demanding evaluation conditions~\citep{geirhos2020shortcut}. In vision--language modeling, \citet{yuksekgonul2022and} demonstrate that strong retrieval performance can coexist with weak sensitivity to attributes, relations, and word order. These findings motivate testing specific semantic distinctions rather than relying on success against broadly mismatched alternatives. Our diagnostics examine analogous concerns in time-series--text alignment, while distinguishing temporal ordering in the numerical signal from ordering in language. We also separate evidence of performance under reduced inputs from claims about the model's internal mechanism or its reliance on those cues under intact inputs.

\paragraph{Ablations and surrogate-data analysis.}
Controlled removal and replacement have a broader methodological history. In forecasting, \citet{tan2024language} find that removing or replacing the language-model component in the evaluated models need not reduce performance, illustrating why architectural inclusion alone does not establish functional contribution. Classical surrogate-data methods generate alternative time series consistent with specified null hypotheses and compare discriminating statistics against the observed data. \citet{theiler1992testing} develop this approach for testing nonlinearity. D3 is related to this general logic, but addresses a different question: which tested reductions still permit measurable alignment performance. Its resampling and Gaussian conditions are therefore diagnostic comparisons, not a classical test of nonlinear dynamics.

\paragraph{Position of the present work.}
Our contribution is an organization of established intervention ideas around explicit inferential limits. D1 probes semantic distinctions against random alternatives; D2 compares perturbation losses across order-dependent and order-invariant descriptions where the dataset permits; and D3 examines residual performance under specified information reductions. Together, these operations connect model behavior to the adequacy of the evaluation itself: whether its metric is discriminative, whether alternative cues remain available, and whether the required contrasts can be constructed.

\section{Metric Saturation}
\label{app:saturation}

\begin{table}[h]
\centering\small
\caption{Reproduced CLaSP auxiliary-judge configurations. At the DistilBERT $t_s=0.5$ setting almost every query--candidate pair is accepted, so the metric cannot discriminate the trained retriever from an untrained control. Sentence-BERT refers to~\cite{reimers2019sentence}.}
\begin{tabular}{@{}lccc@{}}
\toprule
Judge configuration & Accepted pairs & Trained mAP@10 & Untrained mAP@10 \\
\midrule
Sentence-BERT, $t_s=0.5$ & 29.4\% & 0.506 & 0.246 \\
Sentence-BERT, $t_s=0.8$ & 2.6\% & 0.137 & 0.015 \\
DistilBERT, $t_s=0.5$ & 99.7\% & 0.997 & 0.999 \\
DistilBERT, $t_s=0.8$ & 37.7\% & 0.611 & 0.326 \\
\bottomrule
\end{tabular}
\end{table}

\section{Diagnostic 1: Full Component Tables}
\label{app:d1}

\paragraph{Shared SUSHI item construction.}
The shared D1 set contains 279 distinct signals and 5{,}540 two-choice questions: 2{,}770 component-swap items and 2{,}770 paired random distractors. The swap counts for C1--C5 are 205, 410, 280, 990, and 885, respectively; signals can contribute to multiple components. These counts precede human certification and the evaluation of both answer orders for ChatTS, which yields 11{,}080 scored presentations. The retained C4 and N3 subsets are reported below. The ChatTS C2 trend-family set did not undergo equivalent full-census validation.

\begin{table}[h]
\centering\small
\caption{CLaSP component sensitivity across three checkpoints. Chance accuracy is $0.5$. ``Items'' counts swap items; an equal number of matched-random distractors is paired on the same signals before certification. For the census-valid row, $\dagger$ denotes random accuracy over the retained signals, included for context; a paired certified-subset gap is not reported here. Random distractors were not human-certified. Certification chain for C4: $990$ generated $\rightarrow 883$ explicitly pinned $\rightarrow 863$ census-eligible $\rightarrow 738$ certified ($85.5\%$; all 125 exclusions attributable to five identified defect mechanisms).}
\begin{tabular}{@{}llccccl@{}}
\toprule
Component & Items & Signals & Random acc. & Swap acc. & Random $-$ swap & Verdict \\
\midrule
C5 signal regime     & 885 & 248 & 0.953 & 0.984 & $-0.031 \pm 0.006$ & no degradation \\
C2 trend family      & 410 & 177 & 0.987 & 0.951 & $+0.036 \pm 0.007$ & partial \\
C1 trend direction   & 205 & 205 & 0.985 & 0.911 & $+0.075 \pm 0.017$ & partial \\
C3 periodic waveform & 280 & \phantom{0}70 & 0.925 & 0.743 & $+0.182 \pm 0.006$ & partial \\
C4 fluctuation type  & 990 & 240 & 0.969 & 0.599 & $+0.371 \pm 0.007$ & large drop \\
\addlinespace
C4 census-valid      & 738 & 237 & $.969^{\dagger}$ & 0.603 & --- & large drop \\
\bottomrule
\end{tabular}
\end{table}

Component means conceal narrower structure. For C1, five of eight value pairs reach accuracy $1.000$; the aggregate degradation is driven by sawtooth versus reverse sawtooth at $0.440$, asymmetrically---when the true signal is sawtooth, CLaSP prefers the reverse-sawtooth description, giving $0.26$ in the C1 item set and $0.19$ in C3 over the same 28 signals. C3 shows the same pattern: orientation confusions among sawtooth, reverse sawtooth, and triangle run $0.476$--$0.524$, whereas any pair involving a square wave runs $0.893$--$0.988$.

\begin{table}[h]
\centering\small
\caption{TRACE certified narrative-component results (mask seeds 13/14/15). N4 (fluctuation) was omitted because only 33 NOAA descriptions supported clean swaps, below the pre-committed minimum of 100; separately, downsampling SUSHI failed the feature-separability gate. N5 (station location) was introduced as an expected null; its result is a V2 finding. For N3, certification \emph{strengthened} the effect: excising 45 defective items moved swap accuracy from $0.720$--$0.725$ to $0.703$--$0.712$.}
\begin{tabular}{@{}llcccl@{}}
\toprule
Component & Items & Random acc. & Swap acc. & Random $-$ swap & Decision margin \\
\midrule
N2 temporal extent  & 400 & 0.990--1.000 & 0.935--0.950 & $+0.055 \pm 0.007$ & $\approx 0.076$ \\
N1 condition labels & 400 & 0.993--1.000 & 0.875--0.892 & $+0.115 \pm 0.009$ & $\approx 0.048$ \\
N3 trend direction  & 344 & 0.994--1.000 & 0.703--0.712 & $+0.289 \pm 0.007$ & $0.0045$--$0.0048$ \\
\addlinespace
N5 station location & 400 & 1.000 & 0.917--0.935 & $+0.074 \pm 0.009$ & $0.245$--$0.246$ \\
\bottomrule
\end{tabular}
\end{table}

N3 also shows a duration pattern: swap accuracy is $0.619$ for one-week windows ($n{=}90$), $0.736$ for 28-day ($n{=}245$), and $0.852$ for six-month ($n{=}9$, descriptive only). A registered prediction that date-span cues would account for at least $70\%$ of the relevant six-month census failures was missed ($9/17$), so the duration effect remains unresolved by this diagnostic.

\section{Diagnostic 2: Full Perturbation Profiles}
\label{app:d2}

\begin{table}[h]
\centering\small
\caption{CLaSP relative MRR loss by perturbation, order-dependent captions, seeds 42/43/44. Group-specific unperturbed MRR: SUSHI $.304/.309/.358$ ($n{=}135$); TRUCE $.100/.108/.110$ ($n{=}715$).}
\begin{tabular}{@{}lll@{}}
\toprule
Perturbation & SUSHI dependent & TRUCE dependent \\
\midrule
\texttt{sf\_all}  & 76.4\% / 77.4\% / 78.3\% & 65.7\% / 69.9\% / 74.5\% \\
\texttt{ex\_half} & 73.3\% / 76.1\% / 67.8\% & 79.8\% / 84.0\% / 80.1\% \\
masking, 20\%     & 40.5\% / 48.1\% / 15.1\% & 14.0\% / 13.7\% / \phantom{0}1.8\%$^\dagger$ \\
\texttt{sf\_half} & 14.7\% / 24.7\% / 18.0\% & 20.0\% / 24.8\% / 16.2\% \\
\bottomrule
\multicolumn{3}{@{}l@{}}{\scriptsize $^\dagger$ TRUCE masking CIs include zero in all three seeds; this is not evidence of equivalence.}
\end{tabular}
\end{table}

\paragraph{The order-content control.}
On TRUCE, full shuffling costs the dependent group $.066/.075/.082$ MRR while the invariant group ($n{=}18$) changes by $+.064/-.001/+.009$, giving $\dord = +.002\,[-.129,+.073]$, $+.076\,[+.051,+.106]$, $+.073\,[+.052,+.095]$. Seeds 43 and 44 exclude zero and also pass equivalence at the $\pm.05$ margin for the invariant group. In seed 42, $87\%$ of the invariant-group change comes from the caption \emph{the majority is flat}, whose signal rises and then levels off: the caption remains true after rearrangement, yet its signal falls from rank 1 to rank 259. On SUSHI the corresponding values are $+.340/+.102/+.155$, but with only four invariant captions they are reported descriptively and support no verdict.

\begin{table}[h]
\centering\small
\caption{TRACE relative degradation by perturbation and valid-length stratum (range over seeds). Unperturbed MRR: $.579$--$.582$ ($V{=}168$), $.551$--$.572$ ($V{=}180$), $.478$--$.506$ (other). The \texttt{ex\_half}/masking ordering reverses between the two main strata, so no pooled TRACE-wide severity ranking is reported.}
\begin{tabular}{@{}lccc@{}}
\toprule
Condition & $V=168$ ($n{=}1{,}050$) & $V=180$ ($n{=}544$) & other ($n{=}411$) \\
\midrule
\texttt{sf\_all}      & 0.982--0.984 & 0.971--0.976 & 0.962--0.976 \\
\texttt{sf\_half}     & 0.953--0.965 & 0.886--0.901 & 0.874--0.899 \\
\texttt{ex\_half}     & 0.367--0.385 & 0.814--0.823 & 0.703--0.739 \\
masking ($0.3+0.2$)   & 0.691--0.702 & 0.576--0.598 & 0.559--0.604 \\
\bottomrule
\end{tabular}
\end{table}

A duration-labelled subset clarifies the reversal. Every labelled $V{=}180$ row is a six-month series, while $V{=}168$ contains both one-week and 28-day series. The half-exchange removes $47.1\%$ from the one-week group ($n{=}363$), $33.0\%$ from the 28-day group ($n{=}323$), and $84.2\%$ from the six-month group ($n{=}278$). Length alone cannot explain this, since the first two groups share $V{=}168$.

\section{Diagnostic 3: Full Reduction Ladders}
\label{app:d3}

\begin{table}[h]
\centering\small
\caption{Information-reduction ladders. MRR, range across three seeds; $\times$ is the multiple of the pool's chance MRR ($0.0169$ CLaSP, $0.0041$ TRACE). CLaSP rows use order-dependent captions; TRACE rows the 2{,}005 order-dependent queries.}
\begin{tabular}{@{}llcccc@{}}
\toprule
Models (substrate) & $n$ & Original & Shuffled & Resampled & Matched Gaussian \\
\midrule
CLaSP (SUSHI) & 135 & $.304$--$.358$ & $.070$--$.078$ & $.061$--$.107$ & $.015$--$.019$ \\
              &     & $18$--$21\times$ & $4.1$--$4.6\times$ & $3.6$--$6.3\times$ & $0.9$--$1.1\times$ \\
\addlinespace
CLaSP (TRUCE) & 715 & $.100$--$.110$ & $.028$--$.034$ & $.022$--$.031$ & $.023$--$.025$ \\
              &     & $5.9$--$6.5\times$ & $1.7$--$2.0\times$ & $1.3$--$1.8\times$ & $1.4$--$1.5\times$ \\
\addlinespace
TRACE (NOAA)  & 2{,}005 & $.551$--$.564$ & $.0118$--$.0128$ & $.0103$--$.0124$ & $.0052$--$.0058$ \\
              &     & $136\times$ & $3.05\times$ & $2.71\times$ & $1.36\times$ \\
\bottomrule
\end{tabular}
\end{table}

\paragraph{Resample versus Gaussian.}The paired resample--Gaussian contrasts use all SUSHI and TRUCE queries ($n=140$ and $738$), whereas the reduction-ladder table uses the order-dependent subsets ($n=135$ and $715$).
CLaSP/SUSHI: $+.062\,[+.033,+.096]$, $+.052\,[+.020,+.085]$, $+.094\,[+.052,+.141]$ MRR, all excluding zero. CLaSP/TRUCE: $+.005\,[-.005,+.015]$, $+.008\,[-.002,+.017]$, $-.002\,[-.011,+.006]$, none excluding zero. TRACE: resample exceeds Gaussian in every seed at Holm-corrected $p \leq 3.39\times10^{-23}$, and \texttt{sf\_all} likewise at $p \leq 2.9\times10^{-24}$; the Gaussian confidence interval includes chance in two of three seeds.

\paragraph{Is the residual just length?}
For CLaSP/TRUCE, the residual is consistent with a length cue rather than causally attributed to length alone. The mixed pool contains 246 length-12 and 140 length-2048 signals. Ranking randomly within the 246-candidate TRUCE group would yield MRR about $.0247$, close to the Gaussian MRR of $.0232$--$.0252$ on all TRUCE queries. For TRACE, the two main strata do not show the pattern expected from a perfect length matcher. Under Gaussian replacement, the fraction of queries with rank at most the stratum size is $.57$--$.58$ for $V=168$ (rank $\leq1{,}050$, uniform expectation $.52$) and $.28$--$.29$ for $V=180$ (rank $\leq544$, uniform expectation $.27$). These are rank-threshold statistics, not measurements of whether the top-ranked candidates share the query's length, and they do not exclude every possible length-associated cue. One cell resists explanation: in the composite ``other'' stratum, Gaussian MRR reaches $0.0079$--$0.0134$ and the clean $\texttt{sf\_all} \approx \text{resample} > \text{Gaussian}$ ladder does not hold. A possible contributor is the 498 no-variation channels that both surrogate constructions preserve unchanged, but this is untested and retained only as a hypothesis.

\paragraph{Scope.}
Across seeds 13/14/15, resampling retains $1.82\%$, $1.91\%$, and $2.24\%$ of the corresponding unperturbed MRR. The verdict therefore concerns what survives after order is destroyed, not what drives TRACE retrieval normally, and it is bounded to this ladder: other order-free properties surviving one or more surrogate constructions are not excluded.

\section{Discussion}
\label{sec:standard}

\paragraph{Evaluation guidelines.}
The findings suggest five practical checks. First, report an untrained control on the headline metric. Second, report strong non-target baselines, such as length, distribution, text-only, or identity cues, in addition to uniform chance. Third, design minimally different semantic contrasts and order-invariant controls as first-class benchmark annotations. Fourth, report an information-sufficiency frontier rather than a single perturbed score. Fifth, future diagnostic suites can include a positive control with a known decision rule to verify that the intended dependence is recoverable.

\paragraph{Limitations and future work.}
The conclusions remain behavioural. D1 establishes sensitivity to tested distinctions, not semantic understanding. D2 shuffling changes continuity as well as order, and its clean dependent/invariant control is available only on a small TRUCE group ($n=18$). D3 establishes sufficiency only along the tested ladder. CLaSP conclusions concern a reimplementation, and ChatTS uses a forced-choice interface rather than retrieval. Future work should prioritize positive controls, shared substrates and metrics for stronger cross-model comparison, severity-matched temporal interventions, and contrastive benchmark releases. More broadly, time series permit direct manipulation of order and distributional information, making it possible to test not only whether a model scores well, but whether success actually requires the information the benchmark is intended to measure.

Masking severity is not comparable across substrates ($2$ of $12$ points on TRUCE versus $409$ of $2{,}048$ on SUSHI), so masking supports no cross-substrate claim. The SUSHI C4 and TRACE N3 validation exercises failed their pre-registered $95\%$ validity expectations before certification, and the operative plain-language certification criterion is stricter than a corpus-specific alternative identified post hoc; both tallies are recorded. ChatTS demonstrates that the same framework can be adapted to a generative forced-choice interface, but its accuracy scale is not numerically comparable with retrieval MRR; patch-level perturbations have already been evaluated on the 135 order-dependent SUSHI queries. Within-patch shuffling changes accuracy by $-1.85$ percentage points (95\% CI $[-5.56,1.85]$), with a 90\% interval of $[-4.81,1.11]$ points within the $\pm5$-point equivalence margin. Across-patch shuffling lowers accuracy by $21.85$ points (95\% CI $[14.06,29.63]$ for the loss). Future work should test whether this difference persists under severity-matched interventions. Further profile dimensions worth adding are frequency, seasonality, scale, cross-channel dependence, missingness, and irregular sampling.

\section{Quantitative Summary}
\label{app:quantitative-summary}

Table~\ref{tab:main} collects the principal numerical results underlying Table~\ref{tab:profiles}. Brackets denote 95\% confidence intervals; numerical ranges denote variation across seeds. D1 gaps are random-distractor minus component-swap accuracy in percentage points (pp); the CLaSP/SUSHI entry instead reports certified swap accuracy. D2 losses concern order-dependent descriptions and are relative for MRR and absolute for accuracy. The CLaSP D3 paired contrasts use all queries, as distinguished from the order-dependent reduction ladders in Appendix~\ref{app:d3}.

\begin{table}[htbp]
\centering
\footnotesize
\caption{\textbf{Main quantitative results.} Metrics are interpreted within each interface. Full-census validation covers eligible SUSHI fluctuation-type and TRACE trend-direction swaps; ChatTS trend-family swaps lack equivalent validation.}
\label{tab:main}
\setlength{\tabcolsep}{4pt}
\renewcommand{\arraystretch}{1.15}
\begin{tabular}{@{}>{\raggedright\arraybackslash}p{.16\linewidth}>{\raggedright\arraybackslash}p{.28\linewidth}>{\raggedright\arraybackslash}p{.23\linewidth}>{\raggedright\arraybackslash}p{.26\linewidth}@{}}
\toprule
Model / data & D1: Component sensitivity & D2: Full-shuffle effect & D3: Reduced-input performance \\
\midrule
CLaSP / SUSHI & Certified fluctuation-type accuracy: $60.3\%$ $[56.7,64.1]$ & MRR loss: $76.4$--$78.3\%$; only four invariant captions & Resampling--Gaussian gain: $0.052$--$0.094$ MRR; CIs exclude zero in 3/3 seeds \\
\addlinespace
CLaSP / TRUCE & --- & MRR loss: $65.7$--$74.5\%$; order-contrast CIs exclude zero in 2/3 seeds & No detected resampling--Gaussian gain; residual consistent with a length cue \\
\addlinespace
TRACE / NOAA & Trend-direction gap: $29.7$ pp (seed 13) & MRR loss: $97.7$--$97.9\%$; no invariant control & Resampling exceeds Gaussian in 3/3 seeds, retaining $1.8$--$2.2\%$ of unperturbed MRR \\
\addlinespace
ChatTS / SUSHI & Trend-family gap: $32.6$ $[27.5,38.0]$ pp; certified fluctuation-type gap: $7.45$ $[3.38,11.62]$ pp & Accuracy loss: $26.7$ pp & Resampled accuracy: $47.1\%$ $[40.4,53.9]$; no above-chance residual detected \\
\addlinespace
ChatTS / TRUCE & --- & Accuracy loss: $11.3$ pp & Resampled accuracy: $51.2\%$ $[48.1,54.1]$; no above-chance residual detected \\
\bottomrule
\end{tabular}
\end{table}

\paragraph{Negative control.}
All 24 D2 and 12 additional D3 comparisons for the negative control have 90\% intervals within $\pm.05$ absolute MRR. This supports approximate equivalence at that margin as an instrument check, subject to the control's limited baseline performance.

\section{Evaluation Validity}
\label{sec:taxonomy}

The experiments also expose failures of the evaluation itself.

\paragraph{V1: Metric discriminability.}
Under one reproduced CLaSP configuration, the auxiliary judge accepts $99.7\%$ of pairs, so trained and random retrievers score $.997$ and $.999$. A headline metric that cannot distinguish an untrained control cannot support
a substantive interpretation of the measured alignment under that configuration.

\paragraph{V2: Unintended cue availability.}
A benchmark can permit a non-target cue to solve part of the task. In CLaSP/TRUCE, the mixed candidate pool exposes sequence length, a plausible contributor to the bottom-of-ladder residual. In TRACE, station-location substitution was introduced as an expected null but reaches $.917$--$.935$ accuracy and remains $.900$ on the 40 items where only the place name changes; a longest-candidate rule scores only $.496$. The weather channels therefore contain location-predictive information, although the experiment does not distinguish climate signatures from possible station-specific memorization.

\paragraph{V3: Dataset contrastivity.}
Some intended tests cannot be constructed. TRACE has no order-invariant descriptions, so $\dord$ is undefined. Two routes to testing fluctuation were unavailable. Downsampling SUSHI to TRACE's 186-step input limit reduced feature separability from $.929$ to $.773$, below the pre-registered $.85$ gate. Separately, only 33 of 2{,}006 NOAA descriptions supported clean fluctuation swaps, below the pre-committed minimum of 100. These failures limit the available tests; they do not establish that TRACE lacks fluctuation sensitivity.

The three cases differ in mechanism but share a methodological consequence: aggregate performance alone cannot determine whether the intended information was necessary. Information dependence is therefore a property of the model--dataset pair, and the available evaluation controls bound what can be inferred from each pair.

\section{Concrete Diagnostic Examples}
\label{app:examples}

\begin{figure}[htbp]
\centering
\includegraphics[width=\linewidth]{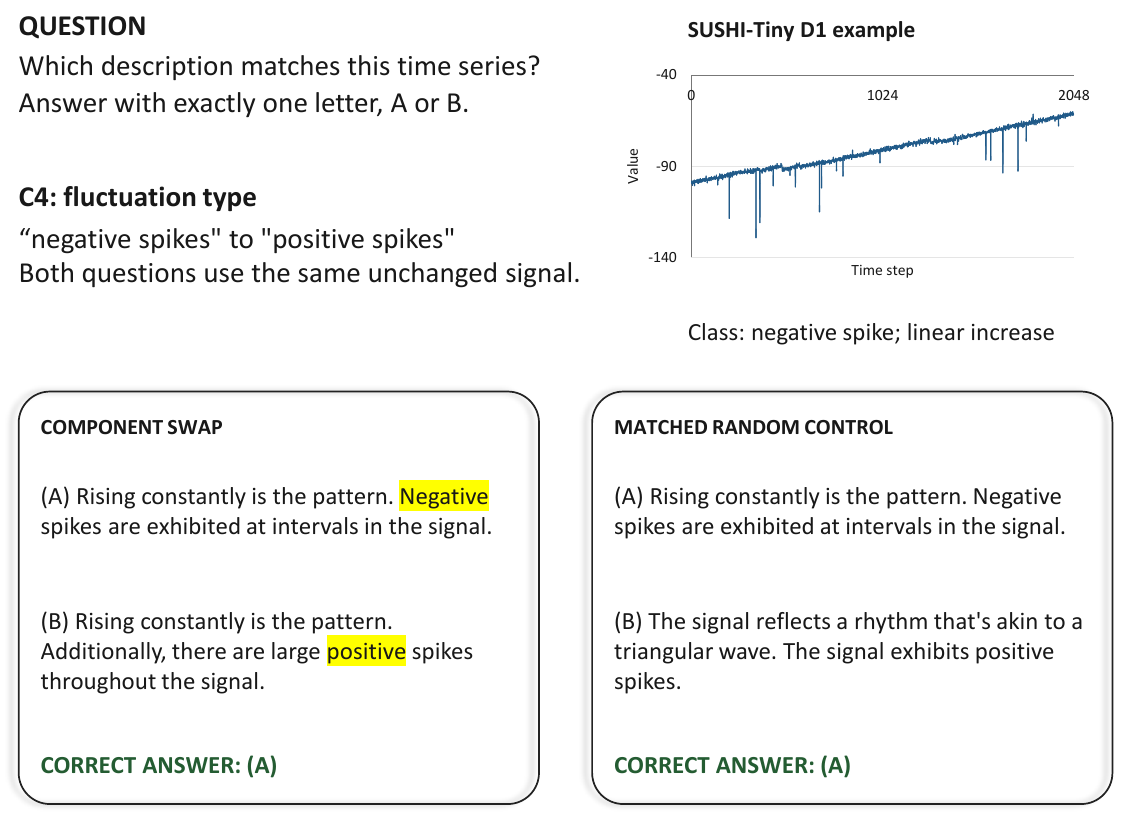}
\caption{\textbf{A certified D1 component-swap item and its matched random distractor.} Both questions use the same 2{,}048-point validation signal and correct description. In the swap, the highlighted negative-spike clause is replaced with a positive-spike clause while the trend clause remains unchanged. This replaces an entire component clause, including its wording, rather than forming a one-word minimal pair. The random distractor comes from a different class with a different fluctuation type and signal shape. The swap belongs to the 738-item certified C4 subset; random distractors were not human-certified. CLaSP scores signal--description similarities; ChatTS evaluates both answer orders, of which one is shown.}
\label{fig:d1-example}
\end{figure}

\begin{figure}[htbp]
\centering
\includegraphics[width=\linewidth]{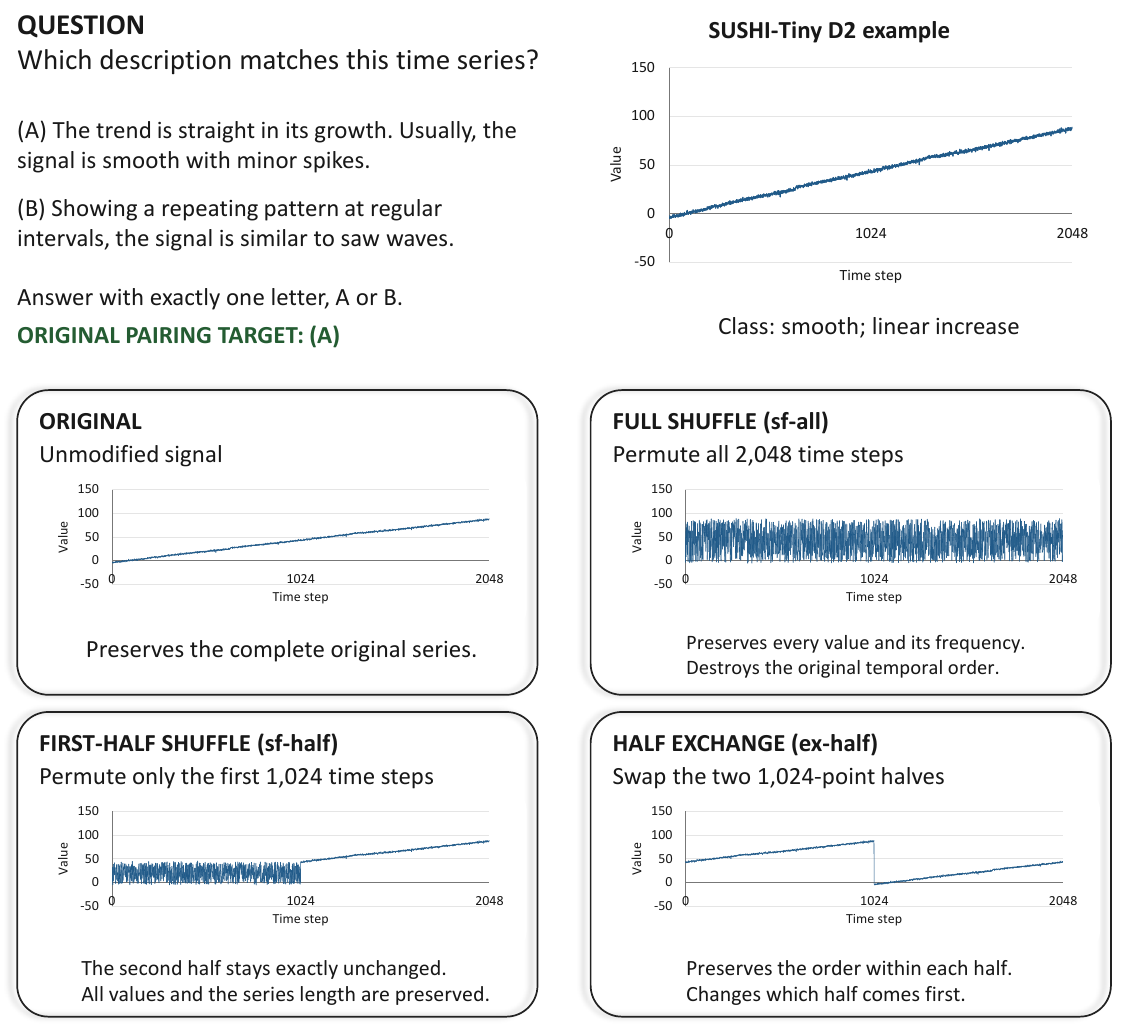}
\caption{\textbf{A D2 example from the ChatTS evaluation on SUSHI.} The original test signal contains 2{,}048 values. Full shuffling permutes all values; first-half shuffling permutes only the first 1{,}024; half exchange swaps the two halves while preserving order within each half. All three retain the exact values and sequence length. The question and both descriptions remain fixed, and scoring retains the original target rather than relabelling each transformed signal. Thus, the indicated correct answer refers to the original pairing; its description need not remain true after perturbation. Both answer orders are evaluated; one is shown. Masking and patch-level conditions are omitted from this illustration.}
\label{fig:d2-example}
\end{figure}

\begin{figure}[htbp]
\centering
\includegraphics[width=\linewidth]{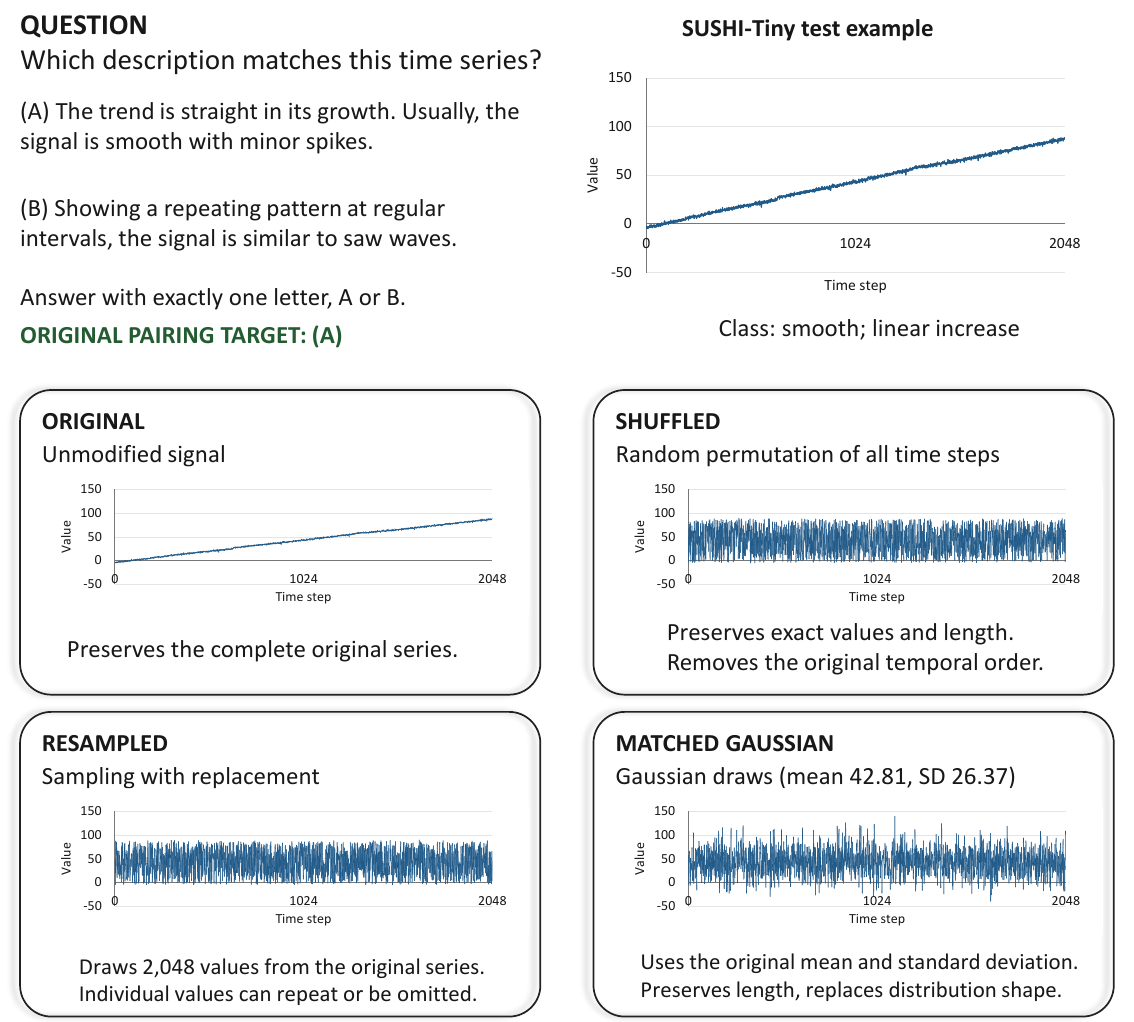}
\caption{\textbf{A D3 example using the same ChatTS/SUSHI item and fixed choices as Figure~\ref{fig:d2-example}.} Each surrogate is generated directly from the original signal, rather than from the preceding panel. Shuffling preserves all observed values; empirical resampling draws 2{,}048 values with replacement; matched Gaussian replacement draws the same number of independent values using the original mean and variance as generating parameters. Finite resampled and Gaussian draws need not exactly reproduce the original histogram or sample moments. Each resulting series then passes through the ChatTS input pipeline, including its offset/scaling prefix. The target remains the original pairing. Comparing performance across these conditions tests what reduced information remains sufficient; the curves alone do not demonstrate model success.}
\label{fig:chatts-d3-example}
\end{figure}

Figures~\ref{fig:d1-example}--\ref{fig:chatts-d3-example} show held-out SUSHI items to make the question construction and input transformations concrete. D1 uses a certified fluctuation-type (C4) swap; D2 and D3 reuse a separate test item. The curves show raw values before model-specific preprocessing. These are input examples, not model predictions or additional performance results.

\subsection{D1: Component swap and random distractor}

\clearpage
\subsection{D2: Temporal perturbations with fixed choices}

\clearpage
\subsection{D3: Information reduction on the same item}

\clearpage

\end{document}